\documentclass[10pt, letter, onecolumn]{arxiv}

\usepackage{iftex}
\ifXeTeX
  \microtypesetup{tracking=false}
\fi

\usepackage{helvet}
\usepackage{lmodern}
\usepackage{marvosym}
\usepackage[bottom,hang,flushmargin]{footmisc}
\usepackage{longtable}
\usepackage{xurl}
\usepackage[nobreak]{cite}

\definecolor{ourdarkblue}{HTML}{0033CC}
\usepackage[colorlinks=true,bookmarks=true,citecolor=ourdarkblue,
            urlcolor=ourdarkblue,linkcolor=ourdarkblue]{hyperref}
\usepackage[noabbrev,capitalize]{cleveref}
\crefname{figure}{Fig.}{Figs.}
\Crefname{figure}{Figure}{Figures}

\graphicspath{{figures/}}

\title{\Large SegScale: Exploring Scaling Laws \\ for Generalizable Medical Image Segmentation}

\makeatletter
\renewcommand{\AB@affilsepx}{\protect\\\protect\Affilfont}
\makeatother
\renewcommand{\Affilfont}{\normalfont\small}
\DeclareRobustCommand{\authoremail}[1]{\href{mailto:#1}{\textcolor{black}{\texttt{#1}}}}
\author[1*]{Sicheng Yang}
\author[1*]{Hongqiu Wang}
\author[1]{Haipeng Zhou}
\author[1]{Fei Song}
\author[1]{Jiashu Xu}
\author[1]{Rui Tang}
\author[2,3]{\authorcr Long Bai}
\author[4]{Guang Yang}
\author[3]{Nassir Navab}
\author[5]{Yike Guo}

\author[1,5\,\protect\Letter]{Lei Zhu}

\affil[1]{The Hong Kong University of Science and Technology (Guangzhou), Guangzhou, China.}
\affil[2]{The Chinese University of Hong Kong, Hong Kong SAR, China.}
\affil[3]{Chair for Computer-Aided Medical Procedures, Technical University of Munich, Munich, Germany.}
\affil[4]{Department of Bioengineering/Imperial-X, Imperial College London, London, UK.}
\affil[5]{The Hong Kong University of Science and Technology, Hong Kong SAR, China.}
\affil[ ]{\authoremail{syang671@connect.hkust-gz.edu.cn}\quad
  \authoremail{leizhu@hkust-gz.edu.cn}}

\begin{document}
\ifXeTeX
  
\fi

\begin{abstract}
Medical image segmentation involves outlining structures across diverse imaging modalities and organs. Existing approaches often rely on task-specific networks or dedicated mask decoders to predict whether each pixel belongs to the target. We found that tracing a boundary one point at a time naturally aligns with the autoregressive generation of large language models. We developed SegScale, a vision--language model that takes an image and a text prompt as input and generates the target's boundary coordinates directly as text. Training and evaluation spanned 270 datasets across 12 imaging modalities. During the training stage, we used 3.62 million images with 16.15 million annotations drawn from 246 datasets after filtering and deduplication. We tested SegScale on 774,619 image--target pairs from 34 public subsets, 77 internal subsets and 24 external datasets. Our results suggest that larger models and more training data improve segmentation performance. We improved mask overlap through reinforcement learning and visualised how the model's attention shifted as it traced each boundary. SegScale demonstrated strong segmentation performance across all three benchmarks. By framing segmentation as next-token prediction, SegScale offers a simple and effective way to make segmentation a native capability of vision--language models, enabling it to benefit directly from advances in training, post-training and inference within the rapidly evolving large language model ecosystem.
\par\bigskip
\renewcommand{\UrlFont}{\ttfamily}
\textsf{\textbf{GitHub:}}~\url{https://github.com/script-Yang/SegScale}\\
\textsf{\textbf{Hugging Face:}}~\url{https://huggingface.co/yscript/SegScale}
\end{abstract}

\maketitle
\begingroup
\renewcommand{\thefootnote}{*}
\footnotetext[1]{Equal contribution.\qquad
  \Letter\,Corresponding author.}
\endgroup

\section{Introduction}
Medical image segmentation is central to many clinical tasks, from measuring tumour volume to planning radiotherapy~\cite{niu2026icurve}. Although frameworks such as nnU-Net have largely automated the design of segmentation pipelines~\cite{isensee2021nnunet}, adapting them to a new task typically requires retraining. Foundation models trained across diverse datasets allow users to specify the target at inference~\cite{zhang2026medsegdb}. Given a medical image and a text prompt naming a structure, a model predicts a binary mask of that structure. Segment Anything Model 3 (SAM3)~\cite{carion2026sam3} and Medical-SAM3~\cite{jiang2026medicalsam3} support this form of prompting, as do BiomedParse~\cite{ds_b76d551de827} and UniBiomed~\cite{wu2026unibiomed}.

Although medical segmentation models increasingly accept language as input, most still produce masks through dedicated decoders~\cite{wu2026unibiomed,chen2026affirmseg}. Once released, these models often evolve in isolation, requiring separate efforts to improve their architectures, training procedures and deployment software. Large language models (LLMs), by contrast, have advanced rapidly in recent years, supported by substantial investment in pre-training, post-training and deployment infrastructure. \textbf{We hypothesise that medical image segmentation can directly benefit from advances in LLMs by becoming one of their native capabilities.} A natural connection lies in the way a boundary is drawn. Tracing a boundary one point at a time closely resembles the autoregressive generation of text~\cite{liu2023polyformer,hamdi2026llmseg}. Recent studies have shown that frozen vision--language models can generate contours on CT and MRI slices~\cite{hamdi2026radcontour,zhang2026medsegharness}. However, whether the principles that have driven progress in language modelling also apply to autoregressive medical image segmentation remains unclear. In particular, how does segmentation performance scale with model size and the amount of training data across diverse medical imaging modalities~\cite{kaplan2020scaling}? Can reinforcement learning further improve segmentation accuracy, given that multiple coordinate sequences can represent the same boundary~\cite{song2026simpleseg,reid2026moondream}?

Here we introduce SegScale, a vision--language model that segments medical images by generating boundary coordinates directly as text, without dedicated mask decoders. Our study spanned 270 datasets across 12 imaging modalities, with 3.62 million images and 16.15 million annotations for training and 774,619 image--target pairs for evaluation. We investigated how segmentation performance scales with model size and training data, and whether reinforcement learning can further improve accuracy by directly optimising mask overlap. We also visualised how SegScale's attention shifts as it traces anatomical boundaries and compared its performance with other models across shared public, internal and external benchmarks.

\section{Results}
\subsection{Problem formulation and dataset}
We represented each mask as one or more polygons by listing the normalised coordinates of successive points along each boundary. For example, given the cardiac MRI shown in \cref{fig:segscale-overview}\textbf{c} and the prompt ``Segment the myocardium'', SegScale learns to generate two coordinate sequences, \([[436,314],\ldots,[434,321]]\) and \([[421,355],\ldots,[420,357]]\), tracing the outer and inner boundaries of the myocardium, respectively.

Across training and evaluation, we used 270 datasets spanning 12 medical imaging modalities, a broader range than either UniBiomed~\cite{wu2026unibiomed} or BiomedParseData~\cite{ds_b76d551de827} covers. As illustrated in \cref{fig:segscale-overview}\textbf{a,b}, segmentation targets range from mitochondria and cell nuclei to retinal vessels, whole organs and lesions such as brain tumours and colorectal polyps. \Cref{tab:dataset-sources} lists the datasets by source. For training, we initially collected 6.47 million images and 25.77 million annotations from 246 datasets, as detailed in \cref{tab:source-inventory}. Filtering and deduplication reduced this collection to 3.62 million unique images and 16.15 million unique annotations (\cref{tab:supervised-training}). We describe the selection criteria in Section~\ref{sec:training-data} of the Methods.

We evaluated SegScale on 774,619 image--target pairs across three benchmarks. This represents approximately 7.5 times the size of the original BiomedParse test set, which contained 102,855 image--mask--label triples~\cite{ds_b76d551de827}. To compare models on identical images and targets, we constructed a shared public benchmark comprising 96,907 pairs from 34 subsets common to the UniBiomed segmentation benchmark~\cite{wu2026unibiomed} and the public BiomedParseData test split~\cite{ds_b76d551de827}. Our internal benchmark comprised 396,440 pairs from 77 subsets of the SegScale collection after excluding all pairs in the shared public benchmark. To assess generalisation to unseen datasets, we evaluated SegScale on a further 281,272 pairs from 24 external datasets excluded from training. Tables~\ref{tab:shared-public-test-by-modality}--\ref{tab:external-test-by-dataset} report detailed results for each benchmark.

\Needspace{8\baselineskip}
\subsection{Overview of the SegScale model}

SegScale uses Qwen3.5-9B~\cite{qwen35nineb} as its base model. The vision encoder converts a medical image into visual tokens, which the language model processes alongside a text prompt specifying the segmentation target. The language model traces the target boundary one point at a time, conditioning each prediction on the coordinates it has already generated. We use the standard language modelling head to generate coordinates as text and rasterise the resulting polygons into a binary mask at the original image resolution.

\begin{figure}[p]
    \centering
    \captionsetup{aboveskip=5pt,belowskip=0pt}
    \includegraphics[width=\linewidth,height=0.830\textheight,keepaspectratio]{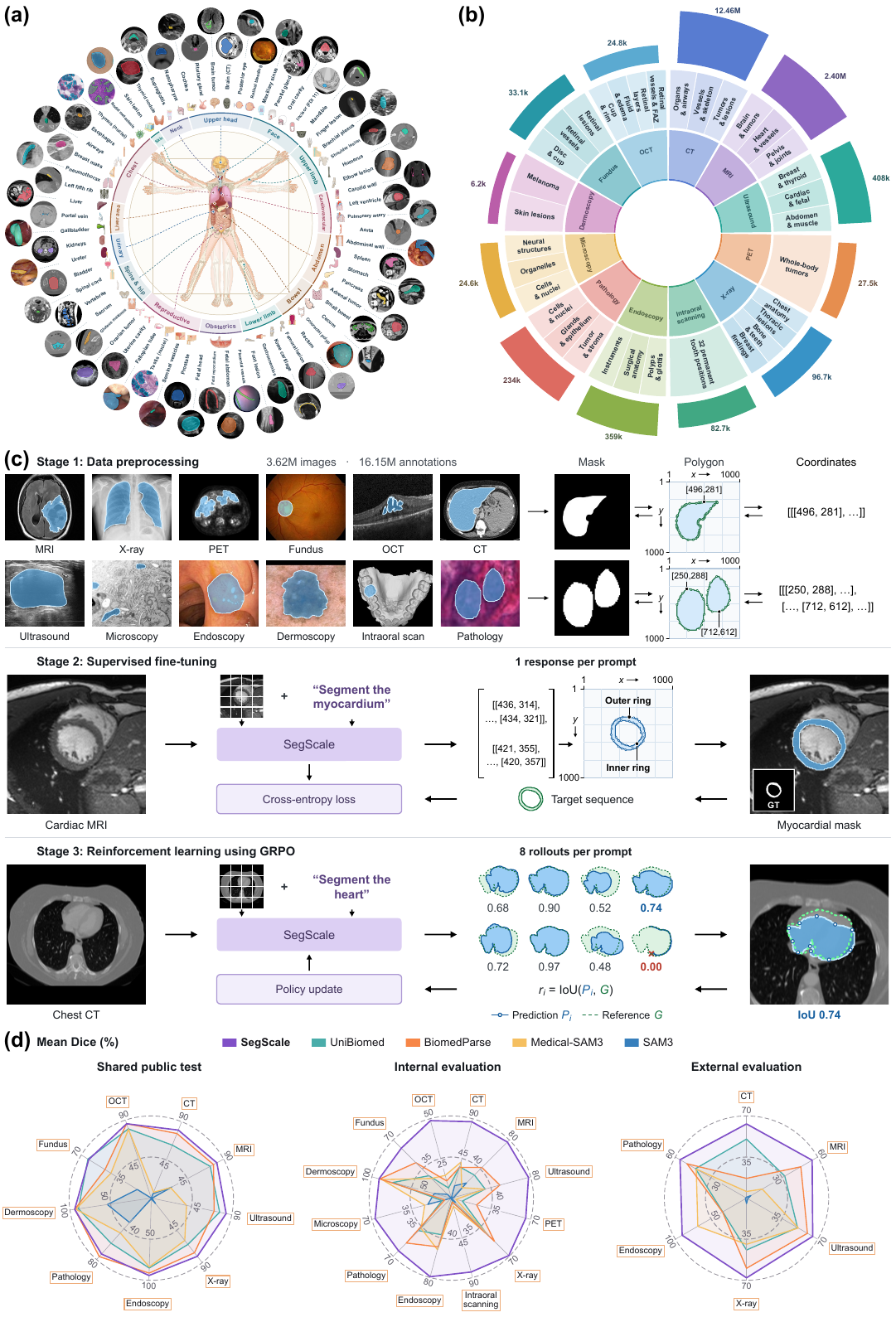}
    \caption{\textbf{Overview of SegScale for autoregressive medical image segmentation.}
    \textbf{a}, Representative segmentation targets across anatomical regions.
    \textbf{b}, Distribution of segmentation targets across 12 imaging modalities. The outer bars indicate the number of training annotations per modality on a logarithmic scale.
    \textbf{c}, Data preprocessing and training of SegScale. Binary masks are converted into sequences of polygon coordinates to represent anatomical boundaries. During supervised fine-tuning, SegScale learns to generate these coordinates autoregressively given an image and a text prompt, as illustrated by the inner and outer boundaries of the myocardium on cardiac MRI. During reinforcement learning, SegScale generates eight responses per prompt and receives rewards based on the IoU between predicted and reference masks. The whole-heart segmentation example on chest CT illustrates seven complete predictions and one truncated prediction, which receives zero reward.
    \textbf{d}, Mean Dice (\%) by modality for SegScale, UniBiomed~\cite{wu2026unibiomed}, BiomedParse~\cite{ds_b76d551de827}, Medical-SAM3~\cite{jiang2026medicalsam3} and SAM3~\cite{carion2026sam3} on the shared public, internal and external benchmarks. Each radial axis has its own scale.}
    \label{fig:segscale-overview}
\end{figure}

After data preprocessing, we trained SegScale in two stages, as illustrated in \cref{fig:segscale-overview}\textbf{c}. We first fine-tuned the model on reference coordinate sequences and then used reinforcement learning to maximise the overlap between predicted and reference masks. The Methods section describes the training objectives and settings.

\clearpage

\begingroup
\linespread{0.98}\selectfont
\setlength{\parskip}{0.4ex}
\Needspace{8\baselineskip}
\subsection{Segmentation performance of SegScale}
\label{sec:segmentation-performance}

SegScale achieved the highest mean Dice score on each benchmark
(Tables~\ref{tab:shared-public-test-by-modality}--\ref{tab:external-test-by-dataset}).
It ranked first among five models on 16 of 34 public subsets, 63 of 77
internal subsets and 16 of 24 external datasets. BiomedParse ranked
second on the first two benchmarks and UniBiomed on the third.

\textbf{Comparison with other vision--language models.}
As shown in \cref{fig:segscale-results}\textbf{a}, SegScale achieved a mean Dice of 80.62\% and a mean IoU of 73.01\%, substantially outperforming the next best model, DeepSeek-V4.1-Flash-1017, which scored 29.15\% and 21.20\%, respectively. Compared with its base model, Qwen3.5-9B, SegScale improved Dice by 70.75 percentage points and IoU by 66.97 percentage points.

\textbf{Performance on the shared public benchmark.}
Across the 34 shared public subsets, SegScale achieved a mean Dice of 80.62\%, compared with 75.23\% for BiomedParse (\(P=0.0240\)), as shown in \cref{fig:segscale-results}\textbf{b}. SegScale outperformed BiomedParse on 18 subsets by an average of 12.09 percentage points and trailed by only 2.15 percentage points on average across the remaining subsets. The difference was particularly pronounced in prostate MRI segmentation on the Medical Segmentation Decathlon, where SegScale improved Dice by 44.65 percentage points over BiomedParse. SegScale achieved the highest mean Dice in six of nine imaging modalities and the highest mean IoU in seven (\cref{tab:shared-public-test-by-modality,tab:shared-public-test-by-dataset}).

\textbf{Performance on the internal benchmark.}
Across the 77 internal subsets, SegScale achieved a mean Dice of 72.21\%, compared with 41.38\% for BiomedParse (\(P=1.81\times10^{-15}\)), as shown in \cref{fig:segscale-results}\textbf{c,d}. SegScale ranked first in both mean Dice and IoU across all 12 imaging modalities (\cref{tab:internal-test-by-modality,tab:internal-test-by-dataset}). 

\textbf{Generalisation to external datasets.}
SegScale ranked first in both mean Dice and IoU across all six imaging modalities (\cref{tab:external-test-by-modality,tab:external-test-by-dataset}). Across the 24 external datasets, mean Dice was 64.04\% for SegScale, 41.49\% for UniBiomed and 40.52\% for BiomedParse. As shown in \cref{fig:segscale-results}\textbf{c,d}, SegScale outperformed BiomedParse on 19 of the 24 external datasets, with a mean improvement of 23.52 percentage points in Dice across all 24 datasets ($P = 8.62 \times 10^{-4}$).

\textbf{Qualitative analysis.}
\Cref{fig:segscale-results}\textbf{e} compares the segmentation masks predicted by different models. In the SUN-SEG example, SegScale captured the entire polyp, whereas BiomedParse and Medical-SAM3 missed its upper portion. In the microscopy image, SegScale, Medical-SAM3 and SAM3 all distinguished neighbouring nuclei, although Medical-SAM3 and SAM3 overestimated the extent of several faint nuclei.

The retinal examples illustrate how SegScale distinguished between the optic disc and the optic rim. In the fundus photograph, SegScale delineated the entire optic disc, whereas BiomedParse left a gap at the centre. In the en face OCT image, SegScale preserved the ring shape of the optic rim by tracing both its inner and outer boundaries. BiomedParse instead segmented mainly the region enclosed by the rim.

\begin{figure}[p]
    \centering
    \captionsetup{aboveskip=5pt,belowskip=0pt}
    \includegraphics[width=\linewidth,height=0.83\textheight,keepaspectratio]{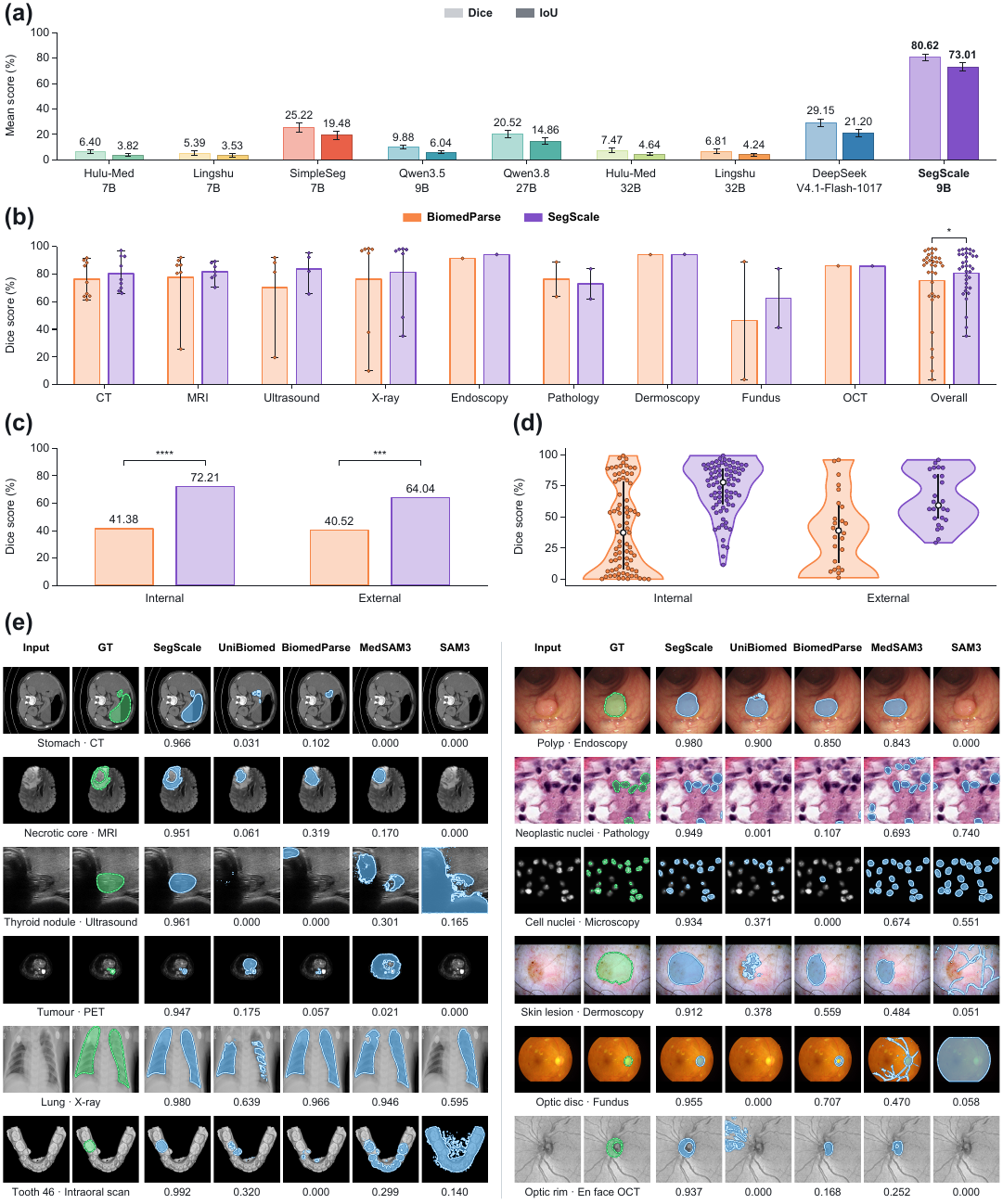}
    \caption{\textbf{Segmentation performance of SegScale across the shared public, internal and external benchmarks.}
    \textbf{a}, Mean Dice and IoU scores of nine vision--language models on the shared public benchmark. Error bars indicate the s.e.m. across 34 subsets.
    \textbf{b--d}, Comparison with BiomedParse, which achieved the highest mean Dice among the four baselines on both the shared public and internal benchmarks.
    \textbf{b}, Dice scores across nine imaging modalities on the shared public benchmark. Bars and whiskers denote the mean and range, respectively.
    \textbf{c,d}, Mean Dice scores (\textbf{c}) and their distributions (\textbf{d}) across 77 internal subsets and 24 external datasets. Coloured dots in \textbf{b,d} represent individual subsets or datasets. White dots and black lines in \textbf{d} denote medians and interquartile ranges, respectively.
    Two-sided paired \(t\)-tests yielded unadjusted \(P\) values of \textsuperscript{*}\(P=0.0240\) (shared public), \textsuperscript{****}\(P=1.81\times10^{-15}\) (internal) and \textsuperscript{***}\(P=8.62\times10^{-4}\) (external).
    \textbf{e}, Qualitative comparison of five segmentation models across 12 imaging modalities. Ground-truth and predicted masks are shown in green and blue, respectively. Dice scores are shown below each prediction.}
    \label{fig:segscale-results}
\end{figure}
\subsection{Scaling effects in SegScale}
\label{sec:scaling}

We investigated whether scaling model size and training data improves both next-token prediction and segmentation accuracy in SegScale. Segmentation performance was evaluated on our shared public benchmark.

\textbf{Model scaling.}
We trained four SegScale models ranging from 0.8B to 9B parameters on the same 25\% of the training data. Increasing model size consistently reduced token loss and improved mean Dice from 51.05\% to 64.58\% (\cref{fig:rl-ablation}\textbf{a}). The gains diminished with increasing model size, with more than half of the overall improvement achieved by scaling from 0.8B to 2B parameters.

\textbf{Data scaling.}
We observed a similar relationship between token loss and segmentation accuracy as we increased the amount of training data (\cref{fig:rl-ablation}\textbf{b}). For the 9B model, increasing the training data fraction from 25\% to 100\% reduced token loss by 17.6\% and improved mean Dice from 64.58\% to 75.08\%.

\Needspace{13\baselineskip}
\subsection{Effects of reinforcement learning}
\label{sec:rl-ablation}

We used mask IoU as the reward for reinforcement learning. As shown in \cref{fig:rl-ablation}\textbf{c}, the mean reward increased steadily during early training before levelling off. Reinforcement learning improved both Dice and IoU for the 9B model in seven of the nine imaging modalities (\cref{fig:rl-ablation}\textbf{d,e}). Across the 34 shared public subsets, mean Dice increased from 75.08\% to 80.62\% and mean IoU from 67.93\% to 73.01\%. Fundus photography showed the largest gain in mean Dice, from 45.33\% to 62.59\%. Most of this improvement came from DRIVE, where Dice increased from 7.77\% to 41.31\%, compared with a modest increase from 82.90\% to 83.86\% on REFUGE.

Reinforcement learning also substantially reduced the frequency of truncated predictions. As SegScale generates boundary coordinates sequentially, it can reach the token limit before completing a contour. We assigned zero Dice and IoU scores to such predictions. Across the 34 subsets, the mean truncation rate fell from 4.175\% to 0.305\% after reinforcement learning. In the CT example shown in \cref{fig:rl-ablation}\textbf{f}, the model reached the token limit after generating 31,603 tokens without completing the liver contour. After reinforcement learning, it traced the entire contour in just 822 tokens, achieving a Dice score of 98.9\%.

\begingroup
\setlength{\intextsep}{7pt}
\begin{figure}[!htbp]
    \centering
    \captionsetup{aboveskip=5pt,belowskip=0pt}
    \includegraphics[width=0.92\linewidth]{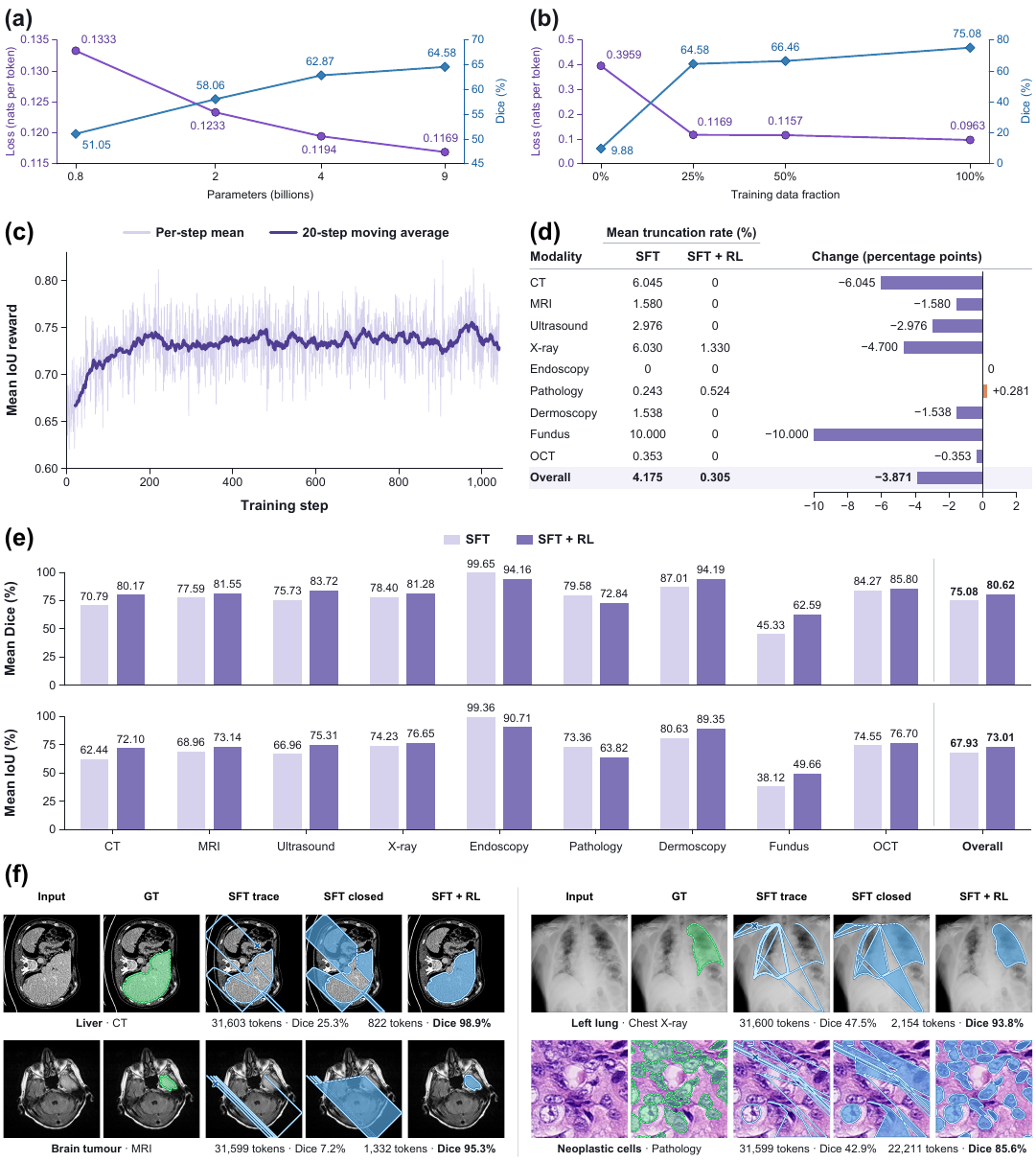}
\caption{\textbf{Scaling and reinforcement learning in SegScale.}
\textbf{a,b}, Token loss (purple) and Dice score (blue) with increasing model size (\textbf{a}, logarithmic scale) and training data fraction (\textbf{b}). In \textbf{b}, we evaluated the 9B model before fine-tuning (0\%) and after fine-tuning on randomly sampled subsets of the SFT training set (25\% and 50\%) or the full set (100\%).
\textbf{c}, Mean IoU reward per training step (light purple) and its 20-step moving average (dark purple) during reinforcement learning.
\textbf{d,e}, Mean truncation rates (\textbf{d}) and segmentation performance (\textbf{e}) across nine imaging modalities and all 34 shared public subsets before and after RL.
\textbf{f}, Representative examples in which SegScale reached the token limit after supervised fine-tuning but completed the segmentation after RL. SFT trace shows the incomplete contour as generated, whereas SFT closed shows the mask obtained by connecting its last complete vertex to the first (white dashed line). SFT + RL shows the complete prediction after RL. Ground-truth and predicted masks are shown in green and blue, respectively. Dice scores for artificially closed contours are shown for illustration only, and truncated predictions received zero scores for both Dice and IoU in the quantitative evaluation.}
    \label{fig:rl-ablation}
\end{figure}
\endgroup

\clearpage
\endgroup

\subsection{Sequential contour tracing and shifts in visual attention}

\begin{figure}[!htbp]
    \centering
    \captionsetup{aboveskip=4pt}
    \includegraphics[width=\linewidth]{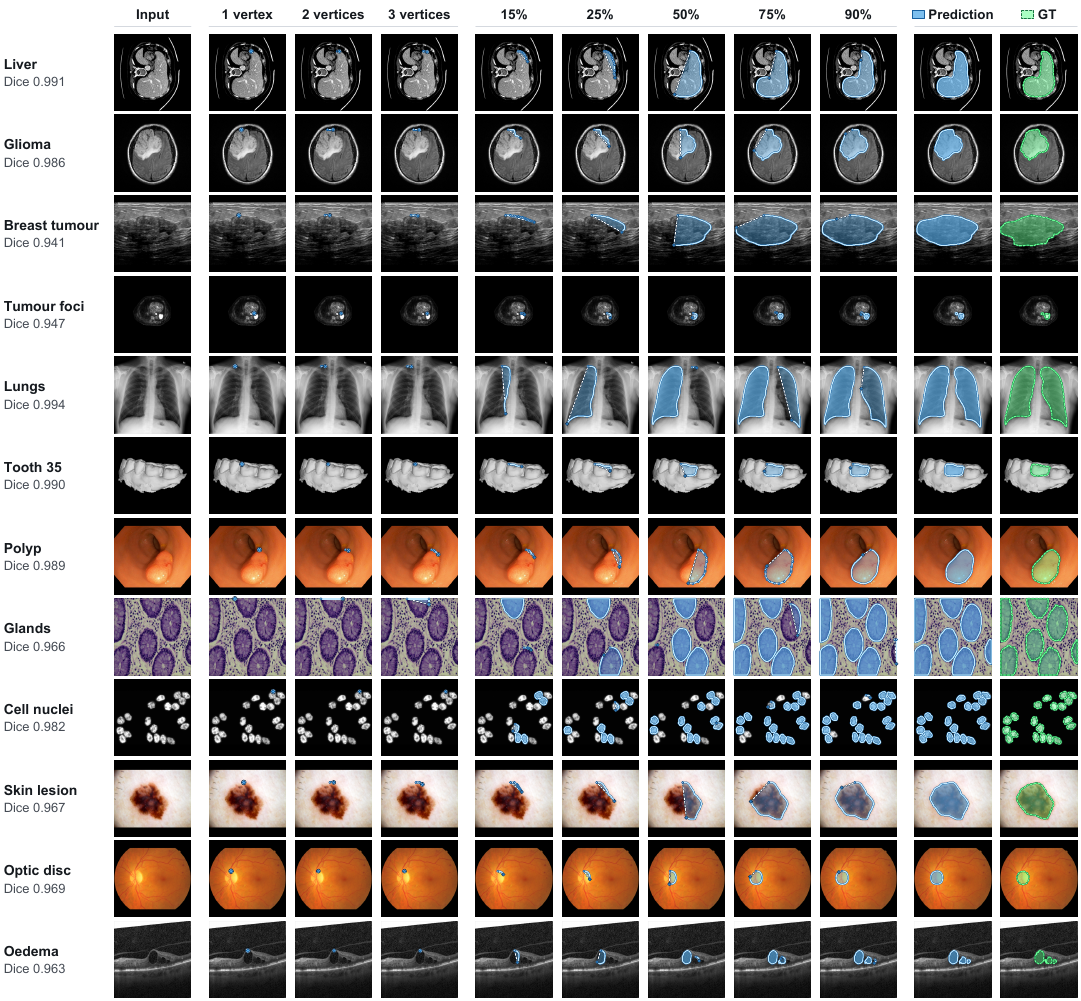}
    \caption{\textbf{Autoregressive contour generation across 12 imaging modalities.}
    Each row illustrates how SegScale progressively traces the target boundary, from the first vertex to the final segmentation mask. Percentages indicate the fraction of vertices generated relative to the complete sequence. White dashed lines connect the endpoints of incomplete contours for visualisation. The final two columns show the predicted masks (blue) and ground-truth masks (green), with the corresponding Dice scores reported alongside each target.}
    \label{fig:segscale-twelve-modalities}
\end{figure}

\Cref{fig:segscale-twelve-modalities} illustrates how SegScale traced target boundaries. For targets comprising multiple separate regions, such as lungs, glands and cell nuclei, SegScale completed one contour before starting the next.

\begin{figure}[!t]
    \centering
    \captionsetup{aboveskip=4pt,belowskip=0pt}
    \includegraphics[width=0.90\linewidth]{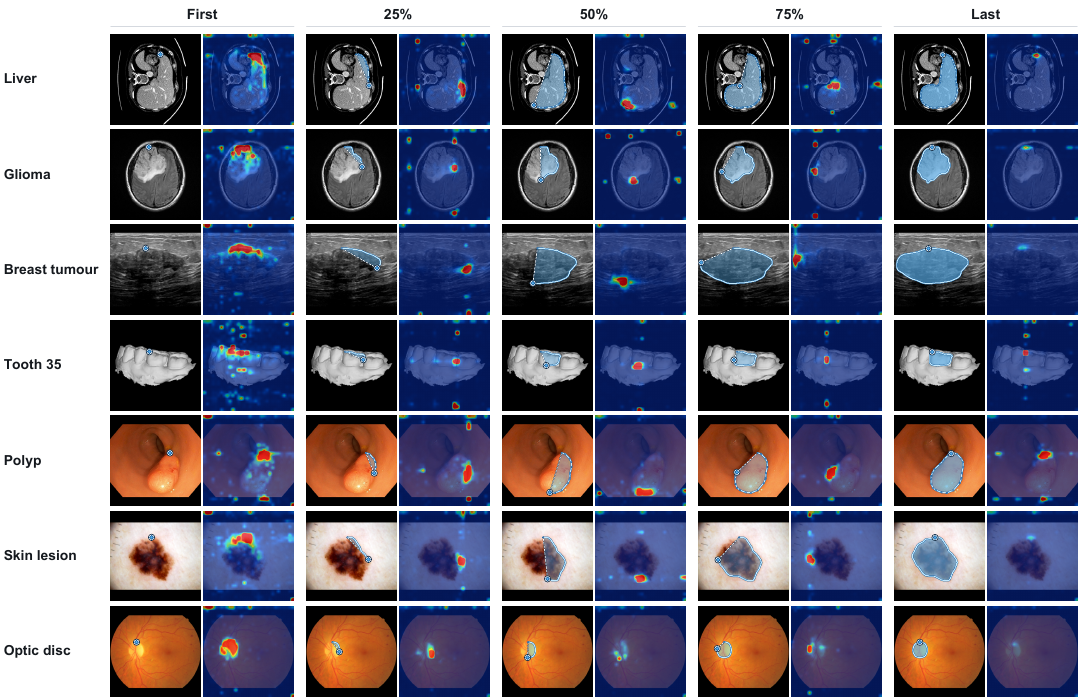}
    \caption{\textbf{Spatial attention during autoregressive boundary tracing in SegScale.}
    Representative examples of how attention shifts as SegScale traces the boundaries of segmentation targets. Each pair shows the progressively generated contour (left) and the corresponding attention map immediately before the circled vertex is predicted (right). Percentages indicate relative positions in the vertex sequence. Warmer colours denote higher attention weights on a common scale.}
    \label{fig:segscale-attention}
\end{figure}

As shown in \cref{fig:segscale-attention}, SegScale's visual attention moved along the target boundary as it generated successive coordinates. In the liver image, attention shifted from the upper margin down the right side of the image and along the lower margin before returning towards the starting point as the contour closed.

\clearpage

\section{Discussion}

SegScale shows that medical image segmentation can be learned as a native capability of vision--language models. By generating boundary coordinates directly as text, a single model can segment diverse anatomical structures and lesions across 12 imaging modalities without a dedicated mask decoder. This formulation opens up opportunities to bring advances in language model training, post-training and inference directly to medical image segmentation.

An open question for scaling autoregressive segmentation is how best to use a fixed training budget. A straight boundary can be described by a few vertices, whereas an irregular lesion may require many more to preserve its shape. Adapting the density of vertices to local boundary curvature could reduce the number of training tokens per image and allow the model to learn from a wider range of examples.

We used mask IoU as the sole reward for reinforcement learning. However, the importance of segmentation errors varies across clinical tasks. A small deviation along the boundary of a large organ may have little effect on IoU, even when it occurs near a critical anatomical structure. Future work could incorporate boundary accuracy and task-specific clinical criteria into the reward.

A limitation of SegScale is the time required to generate long coordinate sequences, particularly for images containing numerous individual objects. Generating separate contours in parallel could accelerate the segmentation of densely packed cells and glands. SegScale could also benefit from ongoing advances in language model inference, such as speculative decoding.

Although SegScale achieved the highest mean Dice on all three benchmarks, its accuracy varied considerably even within the same imaging modality. On external chest radiographs, Dice reached 95.76\% for lung segmentation but only 39.97\% for pneumothorax segmentation. Prospective multicentre studies are needed to assess its clinical utility for individual tasks. Of particular interest is whether SegScale reduces the time clinicians spend delineating structures and which errors persist after manual correction.

\Needspace{15\baselineskip}
\begingroup
\linespread{1.15}\selectfont
\setlength{\parskip}{1.4ex}
\section{Methods}
\subsection{SegScale dataset construction}
\label{sec:training-data}

\textbf{Data sources.}
Of the 270 datasets listed in \cref{tab:dataset-sources}, we used 246 for training and reserved 24 exclusively for external evaluation. Before filtering, the training collection contained 6,473,190 images or slices and 25,770,345 annotation records, including automated labels, weak annotations and negative examples, as detailed in \cref{tab:source-inventory}. For BiomedParseData~\cite{ds_b76d551de827}, IMed-361M~\cite{ds_c88afc71a72c}, MedSegDB~\cite{zhang2026medsegdb} and SA-Med2D-20M~\cite{ye2023samed2d20m}, we recorded the original sources of images and masks separately whenever available.

The training data covered a wide range of anatomical structures and lesions. CT and MRI annotations included organs, bones, muscles, vessels and tumours. Other radiological targets included cardiac chambers on ultrasound, metabolically active lesions on positron emission tomography and pneumothorax on chest radiographs. Beyond radiology, we included individual teeth in intraoral scans, polyps and surgical instruments in endoscopy, skin lesions in dermoscopy, retinal vessels and optic discs in fundus photographs, and retinal layers in optical coherence tomography (OCT).

\textbf{Data curation and quality control.}
We curated the data based on case traceability, annotation reliability, data integrity and permitted use. We removed duplicate annotations and screened for ambiguous target definitions, mismatches between images and masks, and conflicting annotations. Across data sources, we counted images with identical pixel values only once. For both supervised fine-tuning and reinforcement learning, we ensured that the training and evaluation sets were disjoint at the image level. Where reliable identifiers were available, we also checked this separation at the patient or case level.

\textbf{Prompt construction.}
For training and inference, we inserted each annotation's target description
into the user prompt ``Segment the {\small\ttfamily\{target\}} in this image.''
A fixed system prompt specified the JSON format,
coordinate scale and contour ordering
(Appendix~\ref{sec:training-tables}, \cref{tab:segscale-prompts}).

\textbf{Mask-to-polygon conversion.}
Given an image \(I\) and a text prompt \(Q\), we represented the binary mask \(M\) of the target as an ordered sequence of polygons,
\begin{equation}
    P=\mathcal{C}(M)=(C_1,\ldots,C_K), \qquad C_k=\big((x_{k,1},y_{k,1}),\ldots,(x_{k,n_k},y_{k,n_k})\big),
    \label{eq:mask-to-polygon}
\end{equation}
where \(K\) denotes the number of contours and \(n_k\) the number of vertices in the \(k\)th contour. We extracted the outer boundary of each connected component and the inner boundaries of any holes. For example, a single contour can delineate a polyp, whereas two nested contours delineate the myocardium in the cardiac MRI shown in \cref{fig:segscale-overview}\textbf{c}.

We simplified each contour using the Douglas--Peucker algorithm with a default tolerance of 0.1\% of its perimeter. We normalised the horizontal and vertical coordinates by the image width and height, respectively, scaled them by 1,000 and rounded them to integers in the range \([1,1000]\). We then removed zero-length edges and ordered the vertices clockwise from the topmost vertex, choosing the leftmost vertex in case of a tie. We omitted the repeated starting vertex at the end of each contour, sorted the contours by decreasing absolute area and encoded their coordinates as nested lists.

\textbf{Training sample selection.}
To assess how well polygon simplification and coordinate quantisation preserved the original masks, we reconstructed each non-empty reference mask \(M\) from its polygon sequence as \(\widetilde{M}=\mathcal{R}(\mathcal{C}(M))\) and computed the intersection over union (IoU) between \(M\) and \(\widetilde{M}\) (Eq.~\eqref{eq:segmentation-metrics}). For both reconstruction and inference, the rasterisation operator \(\mathcal{R}\) rescaled vertices to the original image dimensions and filled contours using the even--odd rule.

\Needspace{7\baselineskip}
For supervised fine-tuning (SFT), we retained non-empty masks with a reconstruction IoU of at least 0.95 and excluded images with no qualifying masks. This yielded 3,623,416 distinct images and 16,147,201 distinct annotations (\cref{tab:supervised-training}). We applied these filtering criteria only to the training data.

\Needspace{3\baselineskip}
For reinforcement learning (RL), we sampled 100,000 image--prompt pairs from the original training splits, balancing the representation of different segmentation targets.

\textbf{Evaluation sets.}
We constructed three complementary benchmarks to compare SegScale with existing models, assess its performance across imaging modalities and evaluate its generalisation to unseen datasets.

To ensure a fair comparison on identical images and segmentation targets, we constructed a shared public benchmark by matching image--target pairs between the UniBiomed benchmark~\cite{wu2026unibiomed} and the public BiomedParseData test split~\cite{ds_b76d551de827}. This yielded 96,907 pairs across 34 subsets covering nine imaging modalities.

As the shared public benchmark covered only nine of the 12 imaging modalities represented in SegScale, we constructed an internal benchmark from the SegScale test splits to assess performance across the full range of modalities, including PET, intraoral scanning and microscopy. For internal evaluation, we excluded image--target pairs already present in the shared public benchmark and subsets whose documented terms of use did not clearly cover the intended evaluation. This yielded 396,440 image--target pairs across 77 subsets.

To assess whether SegScale generalised beyond the datasets used for training, we evaluated the same model checkpoint on an external benchmark comprising 281,272 image--target pairs from 24 previously unseen datasets across six imaging modalities.

\Needspace{11\baselineskip}
\subsection{Supervised fine-tuning and reinforcement learning}

Let \(x_i\) denote an image and its target description, and \(y_i\) the
reference contour sequence. Its length \(T_i\) includes the end marker
and excludes the prompt. For a batch \(B\), the SFT loss was the mean
negative log-likelihood per response token,
\begin{equation}
    \mathcal{L}_{\mathrm{tok}}(B;\theta)
    = -\frac{1}{\sum_{i\in B} T_i}
      \sum_{i\in B}\sum_{t=1}^{T_i}
      \log p_\theta(y_{i,t}\mid x_i,y_{i,<t}).
    \label{eq:token-loss}
\end{equation}

From the final SFT checkpoint, we ran one epoch of group relative policy
optimization (GRPO)~\cite{shao2024deepseekmath}, sampling eight responses
per prompt (\cref{fig:segscale-overview}\textbf{c}).
Malformed or truncated responses received zero reward.
For each remaining response \(k\), we rasterised
its contours into a mask \(P_k\) and computed IoU with the reference
mask \(G\) within the valid annotation region \(V\),
\begin{equation}
    r_k = \frac{|P_k \cap G \cap V|}{|(P_k \cup G) \cap V|}.
    \label{eq:mask-reward}
\end{equation}
We used the full image when no validity mask was supplied and set
\(r_k=1\) when both masks were empty within \(V\).
GRPO normalised the rewards within each group of eight responses.

\Needspace{25\baselineskip}
\subsection{Experimental settings}
\subsubsection{SegScale training and inference}

\textbf{Training.}
We initialised SegScale from Qwen3.5-9B~\cite{qwen35nineb} and updated all model parameters during both SFT and RL. We resized all input images to \(1{,}024 \times 1{,}024\) pixels and set the maximum sequence length to 32,768 tokens for both training stages. We used the AdamW optimiser with global batch sizes of 192 and 96 for SFT and RL, respectively (\cref{tab:training-hyperparameters}). For GRPO, we set the sampling temperature to 1.0, the policy clipping ratio to 0.2 and the KL penalty coefficient to 0.01 (\cref{tab:grpo-settings}). We used 24~NVIDIA~B200~GPUs for each of the SFT and RL stages.

\textbf{Inference.}
We resized all images to the same resolution as during training and performed inference using vLLM with thinking mode disabled (\cref{tab:computing-environment}). We used greedy decoding (temperature 0) for all SegScale predictions across the shared public, internal and external benchmarks.

\Needspace{7\baselineskip}
\subsubsection{Comparison methods}
\label{sec:comparison-methods}

We used the publicly released weights of all 12 baselines without further fine-tuning. Within each benchmark, all models received identical images and target descriptions, without spatial prompts such as points, bounding boxes or reference masks. We computed Dice and IoU at the reference mask resolution (Section~\ref{sec:segmentation-metrics}).

\textbf{Vision--language models.}
We compared SegScale with eight other vision--language models on all 96,907 image--target pairs in the shared public benchmark (\cref{fig:segscale-results}\textbf{a}). The baselines comprised \mbox{Qwen3.5-9B}~\cite{qwen35nineb}, \mbox{Qwen3.8-27B}~\cite{qwen38twentysevenb}, DeepSeek-V4.1-Flash-1017~\cite{deepseekv41flash1017}, the 7B and 32B variants of both Hulu-Med~\cite{jiang2025hulumed} and Lingshu~\cite{xu2026lingshu}, and SimpleSeg-Qwen2.5-VL-7B~\cite{song2026simpleseg}. All nine models followed the same evaluation protocol.

\Needspace{5\baselineskip}
\textbf{Dedicated segmentation models.}
We compared SegScale with four dedicated segmentation models, SAM3~\cite{carion2026sam3}, Medical-SAM3~\cite{jiang2026medicalsam3}, BiomedParse~\cite{ds_b76d551de827} and UniBiomed~\cite{wu2026unibiomed}, across the shared public, internal and external benchmarks (\cref{fig:segscale-overview}\textbf{d}). We evaluated each model using its official inference settings.

\Needspace{12\baselineskip}
\subsection{Segmentation metrics}
\label{sec:segmentation-metrics}

We computed Dice and IoU for each image--target pair at the original resolution of the reference mask. Let \(P\) and \(G\) denote the sets of foreground pixels in the predicted and reference masks, respectively. We restricted the evaluation to the valid annotation region when available and otherwise used the entire image.
\begin{equation}
    \operatorname{Dice}(P,G) = \frac{2|P \cap G|}{|P| + |G|},
    \qquad
    \operatorname{IoU}(P,G) = \frac{|P \cap G|}{|P \cup G|}.
    \label{eq:segmentation-metrics}
\end{equation}
Here, \(|\cdot|\) denotes the number of pixels. Both metrics were set to 1 when both masks were empty and to 0 when only one was empty.

We first averaged Dice and IoU over all image--target pairs within each subset or dataset. We then computed modality-specific and overall scores as the unweighted means of the corresponding subset or dataset scores. All scores are reported as percentages.

\Needspace{18\baselineskip}
\subsection{Scaling experiments}
\label{sec:scaling-methods}

We evaluated both token loss and Dice on the shared public benchmark across all 34 subsets. We computed token loss under teacher forcing, conditioning each prediction on the image, the text prompt and the preceding reference tokens. We averaged the negative log-likelihood over all reference response tokens and reported the loss in nats per token (Eq.~\eqref{eq:token-loss}). For Dice, we generated contours using greedy decoding and evaluated the reconstructed masks as described in Section~\ref{sec:segmentation-metrics}.

\textbf{Model scaling.}
We compared four pretrained Qwen3.5 models with 0.8B, 2B, 4B and 9B parameters (\cref{fig:rl-ablation}\textbf{a}). To reduce training time, we randomly sampled 25\% of the full SFT training set and fine-tuned all four models on this subset for one epoch using the same sample order and optimisation settings.

\Needspace{5\baselineskip}
\textbf{Data scaling.}
We evaluated the 9B model using 0\%, 25\%, 50\% and 100\% of the full training set (\cref{fig:rl-ablation}\textbf{b}). At 0\%, we evaluated the pretrained model without fine-tuning. For the 25\% and 50\% settings, we randomly sampled the fractions of training examples from the full set. At 25\%, we used the same 9B checkpoint as in the model scaling experiment. At 100\%, we fine-tuned the model on the entire training set.

\Needspace{26\baselineskip}
\subsection{Visual attention during contour generation}
\label{sec:visual-attention}

To visualise how SegScale attended to different image regions as it traced a boundary, we replayed the generated contour sequences with the original images and text prompts, conditioning each prediction on the previously generated tokens.

\textbf{Alignment with contour vertices.}
For each vertex \(v\), we identified the token position \(t_v\) corresponding to the first digit of its \(x\)-coordinate. We extracted attention at position \(r_v=t_v-1\), before the model predicted this digit. Causal masking ensured that neither coordinate of the current vertex was visible to the model.

\Needspace{9\baselineskip}
\textbf{Spatial attention maps.}
We extracted self-attention weights before output gating from all full-attention layers. For head \(h\) in layer \(\ell\), the attention weight assigned to token \(j\) when predicting vertex \(v\) was
\begin{equation}
    \alpha^{\ell h}_{v,j}
    =\frac{\exp\!\left(q_{r_v}^{\top} k_j/\sqrt{d}\right)}
          {\sum_{u=1}^{r_v}
           \exp\!\left(q_{r_v}^{\top} k_u/\sqrt{d}\right)},
    \label{eq:vertex-attention}
\end{equation}
where \(q_{r_v}\) and \(k_j\) denote the \(d\)-dimensional query and key vectors after normalisation and rotary position encoding. The denominator includes all visible image and text tokens.

We reshaped the attention weights of the 1,024 image tokens into a \(32\times32\) spatial grid and averaged them over the 16 heads in each of the eight full-attention layers, \(\mathcal F=\{4,8,12,16,20,24,28,32\}\), to obtain an attention map for each vertex,
\begin{equation}
    A_v(a,b)=\frac{1}{16\,|\mathcal F|}
    \sum_{\ell\in\mathcal F}\sum_{h=1}^{16}
    \alpha^{\ell h}_{v,j(a,b)},
    \label{eq:vertex-map}
\end{equation}
where \(j(a,b)\) denotes the sequence position of the image token at spatial location \((a,b)\). We retained the original attention weights without further normalisation to preserve differences in the total attention allocated to the image across successive vertices.
\par\endgroup

\section{Acknowledgements}
We thank DBCLS for its illustration
\href{https://doi.org/10.7875/togopic.2024.039}{Human anatomy skeleton and organs}
(2024) and icons from \href{https://togotv.dbcls.jp/en/}{TogoTV}
and \href{https://bioicons.com/}{Bioicons}
(\href{https://creativecommons.org/licenses/by/4.0/}{CC~BY~4.0}), and
\href{https://smart.servier.com/}{Servier Medical Art} for its icons on
\href{https://github.com/duerrsimon/bioicons/tree/main/static/icons/cc-by-3.0/Human_physiology/Servier}{Bioicons}
(\href{https://creativecommons.org/licenses/by/3.0/}{CC~BY~3.0}).
In Fig.~\ref{fig:segscale-overview}\textbf{a}, we repositioned limbs,
scaled and overlaid organs, mirrored one kidney and added labels and markers.

\clearpage
\appendix
\section{Data sources}
\label{sec:dataset-sources}

Table~\ref{tab:dataset-sources} lists all 270 datasets used in this study, of which 246 contributed to training and 24 were reserved for external evaluation. For each dataset, we provide a link to the original publication, data provider or dataset release. We thank all the researchers and institutions who collected, annotated and shared these datasets.

\definecolor{segScaleHeader}{HTML}{DACCEF}
\begingroup
\small
\setlength{\tabcolsep}{2pt}
\setlength{\LTleft}{0pt plus 1fill}
\setlength{\LTright}{0pt plus 1fill}
\renewcommand{\arraystretch}{1.09}
\renewcommand{\UrlFont}{\color{ourdarkblue}\rmfamily\fontsize{8}{9.5}\selectfont}
\def\UrlBigBreaks{\do\/\do\-}
\expandafter\def\expandafter\UrlSpecials\expandafter{\UrlSpecials\do\f{\hbox{f}}}
\captionsetup{width=\textwidth}
\begin{longtable}{@{}>{\raggedright\arraybackslash}p{0.275\linewidth}>{\raggedright\arraybackslash}p{0.115\linewidth}>{\raggedright\arraybackslash}p{\dimexpr0.61\linewidth-4\tabcolsep\relax}@{}}
\caption{Source datasets.}\label{tab:dataset-sources}\\
\toprule
\rowcolor{segScaleHeader}\textbf{Dataset} & \textbf{Modality} & \textbf{Source links} \\
\midrule
\endfirsthead
\multicolumn{3}{@{}l}{\tablename\ \thetable\ (continued)}\\
\toprule
\rowcolor{segScaleHeader}\textbf{Dataset} & \textbf{Modality} & \textbf{Source links} \\
\midrule
\endhead
\midrule
\multicolumn{3}{r@{}}{\footnotesize Continued on next page}\\
\endfoot
\bottomrule
\endlastfoot
AbdomenAtlas 1.0 Mini~\cite{ds_a301b8001dd7} & CT & \url{https://huggingface.co/datasets/AbdomenAtlas/AbdomenAtlas1.0Mini} \\
AbdomenCT-1K~\cite{ds_9dab9d8be226} & CT & \url{https://github.com/JunMa11/AbdomenCT-1K}\par \href{https://huggingface.co/datasets/General-Medical-AI/IMed-361M/blob/8159e6127d16c61cb460fb985ed25ef8c42b3dbc/AbdomenCT1K.zip}{\mbox{\footnotesize\textrm{AbdomenCT1K.zip}}} \\
AeroPath~\cite{ds_e7831cc84967} & CT & \url{https://github.com/raidionics/AeroPath}\par \href{https://huggingface.co/datasets/junma/CVPR-BiomedSegFM/tree/343ddc66b80a3fbd2d85f7f196b3b3203faaa424/3D_train_npz_all/CT/CT_Aeropath}{\mbox{\footnotesize\textrm{CT\_Aeropath}}} \\
ATM22~\cite{ds_fbcb56e7b2c3,zhang2022cfda,zheng2021airwaygradient,yu2022break,qin2019airwaynet} & CT & \url{https://atm22.grand-challenge.org/} \\
BTCV~\cite{ds_0655b898582b} & CT & \url{https://doi.org/10.7303/syn3193805}\par \href{https://huggingface.co/datasets/General-Medical-AI/IMed-361M/blob/8159e6127d16c61cb460fb985ed25ef8c42b3dbc/BTCV.zip}{\mbox{\footnotesize\textrm{BTCV.zip}}} \\
CADPE~\cite{ds_ed88d0553b63} & CT & \url{https://ieee-dataport.org/open-access/cad-pe}\par \href{https://huggingface.co/datasets/medicalai/MedSegDB/blob/2dba26eb79e054c6e8316c07e984a0d766a93d81/CADPE.zip}{\mbox{\footnotesize\textrm{CADPE.zip}}} \\
CARE~\cite{zhang2025care} & CT & \url{https://github.com/kanydao/U-SAM}\par \href{https://drive.google.com/file/d/1X_JTfD8Ch-IxmG5VHtKk_xGZT336Fl1Q/view?usp=drive_link}{\mbox{\footnotesize\textrm{CARE.zip}}} \\
Colorectal Liver Metastases~\cite{ds_7ce312ad3e2d,simpson2023clmdata} & CT & \url{https://www.cancerimagingarchive.net/collection/colorectal-liver-metastases/}\par \href{https://huggingface.co/datasets/General-Medical-AI/IMed-361M/blob/8159e6127d16c61cb460fb985ed25ef8c42b3dbc/Colorectal_Liver_Metastases.zip}{\mbox{\footnotesize\textrm{Colorectal\_Liver\_Metastases.zip}}} \\
\end{longtable}
\endgroup

\newcommand{\scoreHeading}[1]{\textbf{#1}}
\newcommand{\baselineHeadings}{%
    \scoreHeading{UniBiomed} & \scoreHeading{BiomedParse} &
    \scoreHeading{Medical-SAM3} & \scoreHeading{SAM3}}
\newcommand{\scoreResultsHeader}[1]{%
    \toprule
    \rowcolor{segScaleHeader}
    #1 & \scoreHeading{SegScale} & \baselineHeadings \\
    \midrule
}
\newcommand{\modalityResultsHeader}{\scoreResultsHeader{\textbf{Modality}}}
\newcommand{\mainDatasetResultsHeader}{\scoreResultsHeader{\textbf{Dataset} & \textbf{Modality}}}

\clearpage
\section{Evaluation results}
\label{sec:evaluation-results}
Tables~\ref{tab:shared-public-test-by-modality}--\ref{tab:external-test-by-dataset} report Dice and IoU for the five models compared in \cref{fig:segscale-overview}\textbf{d} (Section~\ref{sec:comparison-methods}). Bold and underlined values indicate the highest and second-highest scores for each metric, respectively.
\begingroup
\setlength{\intextsep}{5pt}
\setlength{\floatsep}{8pt}
\begin{table}[!htbp]
    \centering
    \footnotesize
    \captionsetup{skip=3pt,belowskip=3pt}
    \setlength{\tabcolsep}{7pt}
    \renewcommand{\arraystretch}{0.93}
    \caption{\textbf{Mean Dice/IoU (\%) by modality in the shared public evaluation.}}
    \label{tab:shared-public-test-by-modality}
\begin{tabularx}{\linewidth}{@{}>{\raggedright\arraybackslash}X|ccccc@{}}
        \modalityResultsHeader
        CT & \textbf{80.17/72.10} & 62.44/53.09 & \underline{76.09/67.24} & 6.96/5.19 & 5.26/4.50 \\
        MRI & \textbf{81.55/73.14} & 73.32/62.85 & \underline{77.44/69.29} & 24.15/18.90 & 25.30/22.00 \\
        Ultrasound & \textbf{83.72/75.31} & \underline{76.45/65.19} & 70.27/62.79 & 39.41/33.97 & 0.76/0.49 \\
        X-ray & \textbf{81.28/76.65} & 64.69/55.81 & \underline{76.25/72.74} & 59.09/50.93 & 7.50/6.07 \\
        Endoscopy & \textbf{94.16/90.71} & 85.07/78.35 & \underline{91.31/86.98} & 83.70/78.18 & 0.89/0.53 \\
        Pathology & \underline{72.84/63.82} & 58.85/46.46 & \textbf{76.14/66.13} & 45.37/33.37 & 31.77/25.62 \\
        Dermoscopy & \textbf{94.19/89.35} & 89.59/82.26 & \underline{94.01/88.85} & 92.82/87.07 & 54.01/49.85 \\
        Fundus & \underline{62.59}/\textbf{49.66} & \textbf{63.38}/\underline{48.89} & 46.30/41.15 & 40.38/28.97 & 14.02/8.27 \\
        OCT & \underline{85.80/76.70} & 79.85/68.18 & \textbf{85.88/76.87} & 79.39/68.70 & 0.00/0.00 \\
        \midrule
        \textbf{Dataset mean} & \textbf{80.62/73.01} & 68.61/58.49 & \underline{75.23/68.17} & 36.19/30.29 & 12.54/10.50 \\
        \bottomrule
    \end{tabularx}
\end{table}

\begin{table}[!htbp]
    \centering
    \footnotesize
    \captionsetup{skip=3pt,belowskip=3pt}
    \setlength{\tabcolsep}{1.65pt}
    \renewcommand{\arraystretch}{0.89}
    \caption{\textbf{Mean Dice/IoU (\%) by dataset in the shared public evaluation.}}
    \label{tab:shared-public-test-by-dataset}
    \begin{tabularx}{\linewidth}{@{}>{\raggedright\arraybackslash}Xl|ccccc@{}}
        \mainDatasetResultsHeader
        AMOS-CT~\cite{ds_98541c2f26ae} & CT & \textbf{93.04/88.33} & 77.46/69.11 & \underline{90.04/84.52} & 4.91/3.88 & 6.74/5.99 \\
        MSD 03 Liver~\cite{ds_5c236915717c} & CT & \textbf{92.79/88.32} & 78.77/73.07 & \underline{88.17/82.36} & 5.31/4.26 & 9.93/8.89 \\
        MSD 08 Hepatic Vessel~\cite{ds_5c236915717c} & CT & \textbf{69.88/57.38} & 32.83/23.50 & \underline{63.79/50.54} & 8.74/7.42 & 1.52/1.36 \\
        MSD 07 Pancreas~\cite{ds_5c236915717c} & CT & \textbf{76.01/66.53} & 57.71/46.36 & \underline{64.03/53.59} & 2.75/2.18 & 22.84/18.89 \\
        LIDC-IDRI~\cite{ds_fac4b3b5a8f0,ds_b76d551de827,armato2015lidc} & CT & \underline{73.18/64.43} & 49.67/39.86 & \textbf{74.03/64.47} & 0.64/0.38 & 0.01/0.00 \\
        COVID-19 CT~\cite{ds_f29ce8d0ad92,ds_0e75dcc13415,ds_b76d551de827} & CT & \underline{85.75}/\textbf{75.93} & 76.32/62.89 & \textbf{85.94}/\underline{75.89} & 33.44/24.09 & 0.00/0.00 \\
        MSD 10 Colon~\cite{ds_5c236915717c} & CT & \textbf{66.07/56.27} & \underline{61.76}/51.31 & 61.36/\underline{52.58} & 2.44/1.60 & 0.03/0.02 \\
        MSD 06 Lung~\cite{ds_5c236915717c} & CT & \textbf{67.71/57.39} & 40.52/30.80 & \underline{65.80/53.91} & 4.39/2.86 & 6.31/5.39 \\
\bottomrule
    \end{tabularx}
\end{table}

\clearpage
\begin{table}[!htbp]
    \centering
    \footnotesize
    \setlength{\tabcolsep}{7pt}
    \renewcommand{\arraystretch}{1.08}
    \caption{\textbf{Mean Dice/IoU (\%) by modality in the internal evaluation.}}
    \label{tab:internal-test-by-modality}
    \begin{tabularx}{\linewidth}{@{}>{\raggedright\arraybackslash}X|ccccc@{}}
        \modalityResultsHeader
        CT & \textbf{86.59/81.09} & 35.41/29.88 & 34.85/30.99 & \underline{40.74/35.86} & 14.01/12.93 \\
        MRI & \textbf{77.20/69.02} & 31.80/25.21 & \underline{42.16/36.26} & 14.46/11.02 & 20.87/18.51 \\
        Ultrasound & \textbf{77.80/69.37} & 34.16/27.20 & \underline{48.89/40.52} & 33.71/27.20 & 2.53/1.87 \\
        PET & \textbf{65.68/55.97} & 9.80/5.80 & \underline{22.40/16.03} & 4.09/2.49 & 0.00/0.00 \\
        X-ray & \textbf{69.23/62.30} & 41.68/36.97 & \underline{52.06/47.96} & 44.51/37.72 & 5.12/3.93 \\
        Intraoral scanning & \textbf{83.76/80.52} & 3.94/2.76 & 4.32/2.98 & \underline{9.21/5.02} & 2.13/1.09 \\
        Endoscopy & \textbf{79.19/71.93} & 36.84/30.98 & 49.08/44.42 & \underline{51.96/46.54} & 0.36/0.26 \\
        Pathology & \textbf{63.49/55.26} & 39.17/31.34 & \underline{54.09/43.72} & 36.39/28.45 & 0.01/0.00 \\
        Microscopy & \textbf{67.19/59.89} & 8.19/4.82 & 5.76/3.31 & \underline{23.39/20.77} & 20.71/17.95 \\
        Dermoscopy & \textbf{90.88/84.60} & 73.56/63.08 & \underline{90.05/83.31} & 87.11/79.69 & 21.40/18.49 \\
        Fundus & \textbf{60.16/51.21} & 26.95/20.13 & \underline{42.69/36.39} & 23.72/15.83 & 4.54/3.22 \\
        OCT & \textbf{48.80/36.97} & 6.41/4.24 & 10.86/7.99 & \underline{14.31/9.79} & 0.00/0.00 \\
        \midrule
        \textbf{Dataset mean} & \textbf{72.21/64.30} & 31.20/25.28 & \underline{41.38/35.72} & 32.20/26.54 & 7.46/6.42 \\
        \bottomrule
    \end{tabularx}
\end{table}

\begingroup
    \footnotesize
    \setlength{\tabcolsep}{1.59pt}
    \renewcommand{\arraystretch}{1.06}
    \captionsetup{width=\linewidth}
    \begin{longtable}{@{}l>{\raggedright\arraybackslash}p{.15\linewidth}|ccccc@{}}
        \caption{\textbf{Mean Dice/IoU (\%) by dataset in the internal evaluation.}}
        \label{tab:internal-test-by-dataset}\\
        \mainDatasetResultsHeader
        \endfirsthead
        \multicolumn{7}{@{}l}{\textbf{\tablename~\thetable} \enspace Internal results by dataset (continued)} \\
        \mainDatasetResultsHeader
        \endhead
        \midrule
        \multicolumn{7}{r@{}}{Continued on next page} \\
        \endfoot
        \bottomrule
        \endlastfoot
        VerSe 2020~\cite{ds_448cf9945cb0} & CT & \textbf{62.31/55.53} & 0.15/0.09 & 6.42/4.53 & \underline{18.73/15.88} & 0.84/0.77 \\*
        AbdomenCT-1K~\cite{ds_9dab9d8be226} & CT & \textbf{93.92/90.19} & 46.18/39.60 & 42.99/38.29 & \underline{51.05/45.89} & 15.91/14.49 \\*
        KiTS23~\cite{heller2023kits23,ds_d6eda3d6d6a8,ds_b76d551de827} & CT & \textbf{89.55/84.62} & 60.36/52.61 & \underline{83.95/77.32} & 15.64/12.80 & 0.57/0.41 \\*
        WORD~\cite{ds_0fc1dc5180d6} & CT & \textbf{86.15/78.68} & \underline{55.11/44.85} & 25.67/21.27 & 34.08/26.59 & 15.15/13.48 \\*
        SegRap2023-Task 01~\cite{ds_1d117d283006} & CT & \textbf{84.74/76.65} & 5.51/3.86 & 0.85/0.59 & \underline{13.43/10.46} & 0.07/0.06 \\*
        KiTS19~\cite{ds_ad75494d3a25} & CT & \textbf{85.96/82.30} & 35.27/27.30 & 57.40/52.27 & \underline{61.43/55.45} & 13.32/12.27 \\*
        PleThora~\cite{ds_03ae7db5c1e0,kiser2020plethoradata,aerts2019nsclcdata} & CT & \textbf{93.44/89.07} & 0.36/0.19 & 2.04/1.13 & \underline{86.44/80.83} & 0.00/0.00 \\*
        FLARE22 (labeled)~\cite{ds_ac101d55c94a,ds_cfb9dfb16458} & CT & \textbf{93.42/89.29} & \underline{57.92/50.88} & 53.61/47.85 & 50.77/44.80 & 40.82/38.66 \\
\end{longtable}
\endgroup

\clearpage
\begin{table}[!htbp]
    \centering
    \footnotesize
    \captionsetup{skip=3pt,belowskip=3pt}
    \setlength{\tabcolsep}{7pt}
    \renewcommand{\arraystretch}{1.24}
    \caption{\textbf{Mean Dice/IoU (\%) by modality in the external evaluation.}}
    \label{tab:external-test-by-modality}
    \begin{tabularx}{\linewidth}{@{}>{\raggedright\arraybackslash}X|ccccc@{}}
        \modalityResultsHeader
        CT & \textbf{63.20/55.75} & \underline{50.28/40.86} & 16.83/13.81 & 5.64/4.22 & 0.82/0.71 \\
        MRI & \textbf{55.33/47.14} & 32.24/25.59 & \underline{45.78/39.05} & 13.26/10.52 & 3.70/3.02 \\
        Ultrasound & \textbf{65.09/54.56} & 50.19/38.59 & \underline{59.90/49.46} & 50.93/42.13 & 1.17/1.06 \\
        X-ray & \textbf{67.87/60.88} & 44.20/39.33 & \underline{59.75/54.19} & 39.33/32.56 & 4.63/2.93 \\
        Endoscopy & \textbf{90.41/84.01} & 33.44/28.49 & 33.73/31.32 & \underline{68.43/61.13} & 1.62/1.48 \\
        Pathology & \textbf{56.05/47.64} & 43.01/35.55 & \underline{50.21/41.86} & 42.38/33.51 & 0.51/0.43 \\
        \midrule
        \textbf{Dataset mean} & \textbf{64.04/56.03} & \underline{41.49}/33.78 & 40.52/\underline{34.69} & 28.77/23.93 & 2.08/1.67 \\
        \bottomrule
    \end{tabularx}
\end{table}

\begingroup
\setlength{\intextsep}{13pt}
\begin{table}[!htbp]
    \centering
    \footnotesize
    \captionsetup{skip=3pt,belowskip=2pt}
    \setlength{\tabcolsep}{2.35pt}
    \renewcommand{\arraystretch}{1.24}
    \caption{\textbf{Mean Dice/IoU (\%) by dataset in the external evaluation.}}
    \label{tab:external-test-by-dataset}
    \begin{tabularx}{\linewidth}{@{}>{\raggedright\arraybackslash}Xl|ccccc@{}}
        \mainDatasetResultsHeader
        CARE~\cite{zhang2025care} & CT & \underline{32.08/23.59} & \textbf{35.59/25.98} & 6.19/4.58 & 1.28/0.81 & 0.01/0.01 \\
        Mayo Pancreas~\cite{suman2024mayopancreas,mccollough2020ldct} & CT & \textbf{56.45/46.51} & \underline{55.96/43.73} & 26.46/21.63 & 1.31/1.08 & 3.53/3.05 \\
        HCC-TACE-Seg~\cite{ds_7303db0578bb,ds_6251df72569a} & CT & \textbf{62.55/55.07} & \underline{39.21/31.99} & 9.39/7.85 & 1.08/0.89 & 0.04/0.03 \\
        Prostate-Anatomical-Edge~\cite{ds_8e60b8082797,thompson2023prostateedge} & CT & \textbf{89.44/84.04} & \underline{52.68/46.12} & 14.34/12.38 & 28.08/20.85 & 0.19/0.19 \\
        CPTAC-PDA~\cite{suman2021cptacpda,nci2018cptacpda} & CT & \underline{48.87/39.81} & \textbf{58.27/46.03} & 36.94/29.99 & 1.24/0.90 & 0.82/0.73 \\
        Colorectal Liver Metastases~\cite{ds_7ce312ad3e2d,simpson2023clmdata} & CT & \textbf{89.81/85.47} & \underline{59.93/51.28} & 7.68/6.42 & 0.87/0.78 & 0.30/0.27 \\
        Spine Generic~\cite{cohenadad2021spine} & MRI & \textbf{41.05/33.29} & 3.08/1.91 & 7.36/5.27 & \underline{9.96/8.73} & 0.00/0.00 \\
        NIH MRISegmenter~\cite{zhuang2025mrisegmenter} & MRI & \textbf{66.89/59.88} & 36.52/30.23 & \underline{58.09/52.65} & 5.36/4.44 & 0.00/0.00 \\
\bottomrule
    \end{tabularx}
\end{table}
\endgroup

\clearpage
\endgroup

\section{Data and experimental settings}
\label{sec:training-tables}
\begingroup
\setlength{\intextsep}{8pt}
\setlength{\floatsep}{12pt}
\captionsetup[table]{width=0.9\linewidth,skip=4pt,belowskip=2pt}
\renewcommand{\arraystretch}{0.96}
\begin{table}[!htbp]
    \centering
    \small
    \caption{Raw data by modality.}
    \label{tab:source-inventory}
    \begin{tabular*}{0.9\linewidth}{@{\extracolsep{\fill}}lrr@{}}
        \toprule
        \textbf{Modality} & \textbf{Raw images} & \textbf{Raw annotations} \\
        \midrule
        CT & 3,803,560 & 19,271,817 \\
        MRI & 1,155,864 & 3,931,500 \\
        Ultrasound & 347,572 & 515,851 \\
        PET & 206,771 & 206,771 \\
        X-ray & 183,795 & 457,515 \\
        Intraoral scanning & 11,400 & 139,544 \\
        Endoscopy & 237,049 & 478,282 \\
        Pathology & 440,776 & 662,422 \\
        Microscopy & 35,653 & 34,229 \\
        Dermoscopy & 10,023 & 10,142 \\
        Fundus & 17,966 & 34,782 \\
        OCT & 22,761 & 27,490 \\
        \midrule
        \textbf{Total} & \textbf{6,473,190} & \textbf{25,770,345} \\
        \bottomrule
    \end{tabular*}
\end{table}

\begin{table}[!htbp]
    \centering
    \small
    \caption{Distinct images and annotations used during the supervised training stage, by modality.}
    \label{tab:supervised-training}
    \begin{tabular*}{0.9\linewidth}{@{\extracolsep{\fill}}lrr@{}}
        \toprule
        \textbf{Modality} & \textbf{Distinct images} & \textbf{Distinct annotations} \\
        \midrule
        CT & 2,243,024 & 12,455,602 \\
        MRI & 703,947 & 2,395,448 \\
        Ultrasound & 243,628 & 408,144 \\
        PET & 27,489 & 27,489 \\
        X-ray & 50,648 & 96,668 \\
        Intraoral scanning & 8,343 & 82,676 \\
        Endoscopy & 152,132 & 358,611 \\
        Pathology & 133,874 & 233,790 \\
        Microscopy & 23,815 & 24,638 \\
        Dermoscopy & 6,201 & 6,201 \\
        Fundus & 15,843 & 33,086 \\
        OCT & 14,472 & 24,848 \\
        \midrule
        \textbf{Total} & \textbf{3,623,416} & \textbf{16,147,201} \\
        \bottomrule
    \end{tabular*}
\end{table}

\begin{table}[!htbp]
    \centering
    \small
    \renewcommand{\arraystretch}{1.02}
    \caption{Hyperparameters for supervised fine-tuning and reinforcement learning.}
    \label{tab:training-hyperparameters}
    \begin{minipage}{0.9\linewidth}
    \setlength{\parskip}{0pt}
    \setlength{\tabcolsep}{4pt}
    \begin{tabularx}{\linewidth}{@{}p{0.41\linewidth}*{2}{>{\centering\arraybackslash}X}@{}}
        \toprule
        \textbf{Hyperparameter} & \textbf{SFT} & \textbf{RL (GRPO)} \\
        \midrule
        Optimizer & AdamW & AdamW \\
        Adam coefficients $(\beta_1,\beta_2)$ & $(0.9, 0.999)$ & $(0.9, 0.999)$ \\
        Peak learning rate & $10^{-5}$ & $1 \times 10^{-6}$ \\
        Final learning rate & $1 \times 10^{-6}$ & $1 \times 10^{-6}$ \\
        Learning rate schedule & Cosine decay & Constant \\
        Warmup steps & 1,000 & 0 \\
        Weight decay & 0.01 & 0.01 \\
        Gradient norm clipping & 1.0 & 1.0 \\
        Global batch size & 192 & 96 \\
        Epochs per sampling list & 1 & 1 \\
        Max sequence length (tokens) & 32,768 & 32,768 \\
        Input image size (pixels) & $1024 \times 1024$ & $1024 \times 1024$ \\
        \bottomrule
    \end{tabularx}
    \end{minipage}
\end{table}

\clearpage
\endgroup
\begingroup
\setlength{\intextsep}{22pt}
\setlength{\floatsep}{22pt}
\captionsetup[table]{width=0.9\linewidth,skip=6pt,belowskip=3pt}
\renewcommand{\arraystretch}{1.2}
\setlength{\aboverulesep}{4pt}
\setlength{\belowrulesep}{4pt}
\begin{table}[!htbp]
    \centering
    \small
    \caption{GRPO hyperparameters.}
    \label{tab:grpo-settings}
    \setlength{\tabcolsep}{4pt}
    \begin{tabularx}{0.9\linewidth}{@{}p{0.41\linewidth}X@{}}
        \toprule
        \textbf{Setting} & \textbf{Value} \\
        \midrule
        Reward & Mask IoU \\
        Responses per prompt & 8 \\
        Sampling temperature & 1.0 \\
        Policy clip ratio & 0.2 \\
        KL penalty coefficient & 0.01 \\
        \bottomrule
    \end{tabularx}
\end{table}

\begin{table}[!htbp]
    \centering
    \small
    \caption{Hardware and software for training and inference.}
    \label{tab:computing-environment}
    \setlength{\tabcolsep}{4pt}
    \begin{tabularx}{0.9\linewidth}{@{}p{0.41\linewidth}X@{}}
        \toprule
        \textbf{Setting} & \textbf{Configuration} \\
        \midrule
        Training framework & verl 0.9.1 \\
        Platform & PyTorch 2.11.0 with CUDA 13.0 \\
        Training GPUs per stage (SFT and RL) & $24 \times$ NVIDIA B200 \\
        Distributed strategy & PyTorch FSDP2 with hybrid sharding (HSDP) \\
        FlashAttention & 2.8.3 \\
        Flash Linear Attention (FLA) & 0.5.2 \\
        Compute precision & BF16 \\
        Gradient checkpointing & Enabled \\
        Dynamic batching & Enabled \\
        Padding removal & Enabled \\
        Thinking mode & Disabled \\
        \midrule
        Inference engine & vLLM 0.24.0 \\
        \bottomrule
    \end{tabularx}
\end{table}

\begin{table}[!htbp]
    \centering
    \caption{SegScale prompts. {\small\ttfamily<image>} marks the input image
    and {\small\ttfamily\{target\}} stands for the target description.}
    \label{tab:segscale-prompts}
    \linespread{1.15}\small
    \begin{tabularx}{0.9\linewidth}{@{}l>{\raggedright\arraybackslash\ttfamily}X@{}}
        \toprule
        \textbf{System prompt} &
        You segment the requested target in a medical image. Output only a JSON array of polygon rings,
        with schema [[[x,y],...],...]. Do not output prose, Markdown, class names, or confidence scores.
        Coordinates are integers: round(x/image\_width*1000), round(y/image\_height*1000), clipped to [1,1000].
        List all external and hole boundaries; reconstruction uses the even-odd fill rule.
        Use clockwise rings starting at their topmost then leftmost vertex, ordered by decreasing absolute area. \\
        \midrule
        \textbf{User prompt} & <image>\newline
        Segment the \{target\} in this image. \\
        \bottomrule
    \end{tabularx}
\end{table}
\clearpage
\endgroup

\clearpage
\begingroup
\bibliofont
\setlength{\parskip}{0pt}
\renewcommand{\UrlFont}{\normalfont}
\bibliographystyle{segscale-nature}
\bibliography{references}
\endgroup

\end{document}